\documentclass[letterpaper,journal]{IEEEtran}
\usepackage{amsmath,amsfonts}
\usepackage{algorithmic}
\usepackage{array}
\usepackage{textcomp}
\usepackage{stfloats}
\usepackage{url}
\usepackage{amssymb}
\usepackage[nocheckfootnote]{flushend}
\usepackage{pifont}
\usepackage{verbatim}
\usepackage{subcaption}
\usepackage{graphicx}
\usepackage{color}
\usepackage{booktabs}
\usepackage{xcolor}
\usepackage{makecell}
\usepackage{multirow}
\usepackage{tabularx}
\usepackage{adjustbox}
\usepackage{colortbl}
\usepackage{hyperref}
\hypersetup{hidelinks}
\usepackage{cite}
\usepackage{caption}
\newcommand{\thickvrule}{\vrule width 0.6pt}

\definecolor{mycolor}{RGB}{120, 170, 220}
\def\BibTeX{{\rm B\kern-.05em{\sc i\kern-.025em b}\kern-.08em
		T\kern-.1667em\lower.7ex\hbox{E}\kern-.125emX}}

\begin{document}

	\title{ViTAE: Towards Bridging the Visual-Tactile Gap
		Through Cross-Prompted Context Prediction}
	\author{Chen Guo, Ting Zhang, Aiping Huang, Yang Cao, \textit{Member, IEEE}, \\ Tiesong Zhao, \textit{Senior Member, IEEE}, and Zheng-Jun Zha, \textit{Member, IEEE}

		\IEEEcompsocitemizethanks{

		This work was supported in part by the National Science Foundation of China (Grant No.~62571131) and in part by the Funds for the Innovation of Policing Science and Technology, Fujian Province (Grant No.~2026YZ040001). \emph{Corresponding author: Tiesong Zhao.}

		C. Guo, T. Zhang, and A. Huang are with the Fujian Key Laboratory of Intelligent Processing and Wireless Transmission of Media Information, College of Physics and Information Engineering, Fuzhou University, Fuzhou 350108, China, and also with the Fujian Science \& Technology Innovation Laboratory for Optoelectronic Information, Fuzhou University, Fuzhou 350108, China (e-mails: gcfengxu@163.com, ting\_zhang369@163.com, sxxhap@163.com).

		T. Zhao was with the Fujian Key Laboratory of Intelligent Processing and Wireless Transmission of Media Information, College of Physics and Information Engineering, Fuzhou University, Fuzhou 350108, China. He is now with the MoE Key Laboratory of Brain-inspired Intelligent Perception and Cognition, University of Science and Technology of China, Hefei 230027, China (e-mail: t.zhao@fzu.edu.cn).

		Y. Cao and Z.-J. Zha are with the MoE Key Laboratory of Brain-inspired Intelligent Perception and Cognition, University of Science and Technology of China, Hefei 230027, China (e-mails: \{forrest, zhazj\}@ustc.edu.cn).

		}}
	\maketitle
	\begin{abstract}
	Learning coordinated and complementary visual-tactile representations is essential for robots to interact with the physical world. Existing multimodal self-supervised learning methods typically align global representations across modalities or reconstruct masked content within each modality. However, the spatial gap between global vision and local touch makes cross-modal prediction ambiguous. A single camera view can correspond to different tactile observations depending on the contact location. In this paper, we present the Visual-Tactile masked AutoEncoder (ViTAE), which combines masked data modeling with a pretext task called cross-prompted context prediction. ViTAE uses modality-specific encoders followed by parallel decoder and predictor branches. The shared decoder reconstructs masked patches in visual and tactile images. In both directions of cross-modal prediction, features from a subset of target patches serve as contextual prompts. Guided by these prompts, the predictor uses learnable queries to infer the embeddings of the remaining target patches from source features. Experiments show that ViTAE achieves competitive performance on diverse downstream tasks, and improves spatial correspondence between vision and touch.
	\end{abstract}

	\begin{IEEEkeywords}
	multimodal self-supervised learning, visual-tactile image representations, masked autoencoder.
	\end{IEEEkeywords}

\section{Introduction}\label{sec1}
\IEEEPARstart{A}{chieving} human-level dexterous manipulation remains a key challenge in robotics and embodied artificial intelligence \cite{duan2022survey, luo2025tactile, triantafyllidis2023hybrid}. Robots performing fine-grained manipulation must adapt to changes in their surroundings, especially outside structured industrial settings. Tactile perception endows robots with dexterity, adaptability, and an in-depth understanding of physical interactions. Recent years have witnessed significant advances in vision-based tactile sensors \cite{yuan2017gelsight, donlon2018gelslim, lambeta2020digit}, which express tactile sensations through 2D imagery. Several tactile-related datasets have been constructed using diverse sensors, often accompanied by multimodal annotations including visual images \cite{visgel, tag, ofr, calandra, anytouch}, textual descriptions \cite{tvl}, and force data \cite{liuvtdexmanip}. Among them, visual and tactile images are naturally complementary. Vision provides global contextual and geometric information, while touch offers fine-grained texture and local deformation. Their synergy proves beneficial for tasks that require dense contact reasoning and precise manipulation control \cite{calandra, unitouch, anytouch}.
\begin{figure}[t]
	\begin{center}
		\begin{minipage}{0.98\linewidth}
			\centering
			\includegraphics[width=0.9\linewidth]{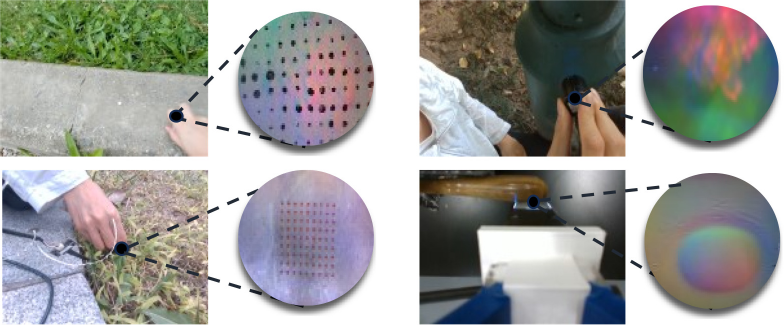}
			\subcaption{}
			\label{fig:fig1a}
			\vspace{5pt}
		\end{minipage}
		\begin{minipage}{0.98\linewidth}
			\centering
			\includegraphics[width=0.95\linewidth]{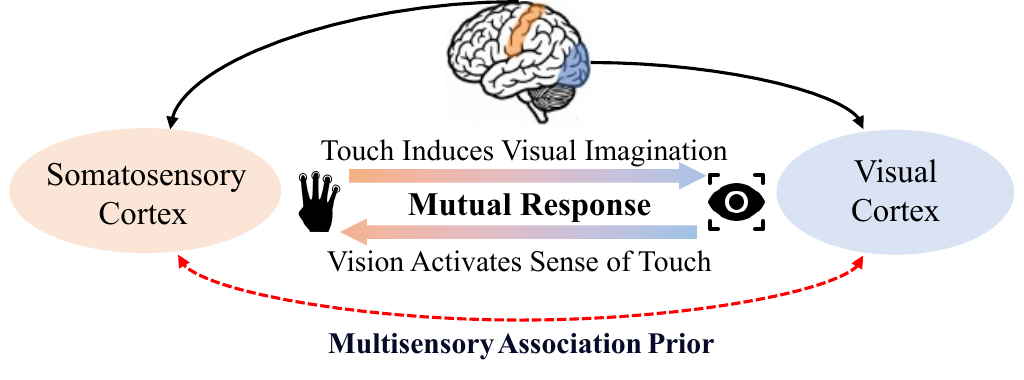}
			\subcaption{}
			\label{fig:fig1b}
		\end{minipage}
		\caption{(a) Visual and tactile images captured by different sensors. The camera captures the wider scene, whereas the tactile sensor records only the small contact region marked by a dot. (b) The synergy of the human sensory system forms a unified perception of the environment. Visual observation of touch activates tactile regions of brain, while tactile sensations can induce corresponding visual imagery. Constructing accurate multisensory associations requires prior knowledge.}
	\end{center}
	\vspace{-20pt}
\end{figure}

Visual--tactile datasets pair a local tactile observation with an image of the surrounding scene~\cite{visgel, tag, of2, ofr, tvl, calandra, anytouch}. The pairing alone does not specify which region of the scene the sensor touched~\cite{visgel, luo2025tactile, sun2025tactile}. A single camera view can thus correspond to several plausible tactile observations (Fig.~\ref{fig:fig1a}), making the global-to-local mapping ambiguous~\cite{visgel}. Moreover, manual annotations of visual and tactile data are resource-intensive and difficult to scale \cite{anytouch}. Thus, self-supervised learning (SSL) on large-scale unlabeled data has emerged as a key direction for learning coordinated visual-tactile representations.

\begin{figure}[t]
	\centering
    \newcommand{\figTwoPanel}[3]{%
        \begin{minipage}[t]{#1\linewidth}
            \centering
            \includegraphics[scale=0.59]{figs/fig2#2.pdf}
            \subcaption{#3}\label{fig:fig2#2}
        \end{minipage}%
    }
    \figTwoPanel{0.47}{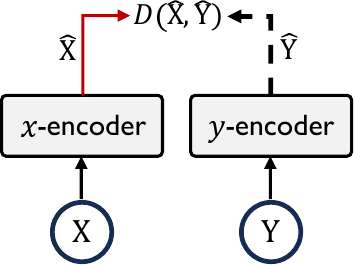}{ID-Based Architecture}%
    \figTwoPanel{0.53}{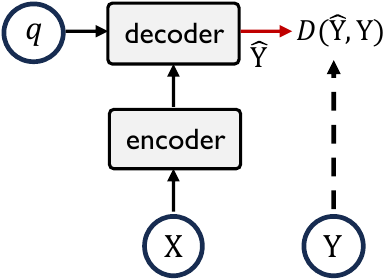}{MDM-Based Architecture}\par
    \vspace{9pt}
    \figTwoPanel{0.40}{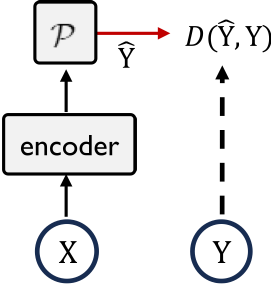}{Cross-Modal Prediction}%
    \figTwoPanel{0.60}{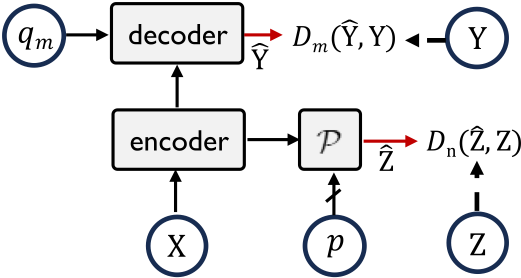}{ViTAE Architecture}\par
	\caption{Computational graphs of common architectures for multimodal SSL. The framework learns the relationship between its input and the target. \textbf{(a)} ID-Based methods learn an encoder that outputs similar embeddings for paired inputs $\mathbf{(X, Y)}$ and dissimilar ones for mismatched samples via the distance function $D(\cdot)$. \textbf{(b)} MDM-Based methods construct an encoder-decoder architecture that reconstructs the target from input $\mathbf{X}$, conditioned on the variable $\mathbf{q}$. \textbf{(c)} The predictor $\mathcal{P}$ predicts the target from the source modality alone. \textbf{(d)} ViTAE also uses contextual prompts $\boldsymbol{\mathit{p}}$ from the target modality to guide the prediction of $\mathbf{Z}$. %
	Arrows in red show gradient flow. Dotted lines indicate supervision.}
	\label{fig2}

\end{figure}
One of the most versatile SSL paradigms for learning multimodal representations is instance discrimination (ID), which learns to discriminate whether samples from heterogeneous modalities belong to the same pair \cite{moco,simclr,jepa, wang2023self} (Fig. \ref{fig:fig2a}). Masked data modeling (MDM) has garnered significant attention as a resource-efficient paradigm for learning rich intra-modal structures by reconstructing masked content from visible patches \cite{mae, cae, li2025cross} (Fig. \ref{fig:fig2b}). However, IDs operate at the global level that often fail to capture inter-modal spatial sensitivity, while MDMs focus on intra-modal context modeling that lacks explicit cross-modal alignment \cite{zong2024self}. Existing tactile-related SSL approaches also suffer from similar limitations in multimodal settings \cite{tag,mvitac,vitapes}, or focus on unimodal tactile learning \cite{t3, higuera2025sparsh, guptasensor}, leaving the challenge of learning globally-to-locally coordinated representations under-explored. %

As shown in Fig.~\ref{fig:fig1a}, the camera captures both the pavement and the adjacent grass. The sensor touches the pavement, but contact with the grass could produce a different tactile pattern at the same position on the sensor grid. In direct cross-modal prediction (Fig.~\ref{fig:fig2c}), a positional query specifies where to predict on this grid but cannot identify which surface was touched. To address this ambiguity, we draw inspiration from how the human brain integrates vision and touch (Fig.~\ref{fig:fig1b}). Visual and somatosensory maps in the brain are closely linked~\cite{hedger2025vicarious}. When two visual patterns compete for perception, a matching tactile cue can favor one of them~\cite{lunghi2013touch}. This observation suggests that even partial information from the target modality can help resolve ambiguity in cross-modal prediction. Tactile texture can distinguish pavement from grass, while visual context helps interpret a local touch.

Motivated by these observations, we introduce the Visual-Tactile masked AutoEncoder (ViTAE)\footnote{ViTAE here denotes our visual--tactile pretraining framework. Xu et al.~\cite{xu2021vitae} use the same acronym for a vision transformer.} to bridge the spatial gap between visual and tactile observations. As illustrated in Fig.~\ref{fig:fig2d}, ViTAE integrates two complementary self-supervised pretext tasks. For masked data modeling, we extend the Masked Autoencoder (MAE)~\cite{mae} to the visual--tactile setting with modality-specific encoders and a shared decoder to capture intra-modal structures through pixel reconstruction. For cross-modal representation learning, we propose Cross-Prompted Context Prediction (CPC), which conditions cross-modal latent prediction on partial observations from the target modality. Specifically, we partition the target observation into two complementary sets of patches. One set provides instance-specific contextual prompts to guide the prediction of the other set from the source modality. By performing this prediction bidirectionally, ViTAE learns visual--tactile associations under partial spatial correspondence without requiring explicit contact annotations.

We report the results on extensive downstream visual-tactile tasks, including material property recognition, cross-modal retrieval, and robotic grasping. Our contributions are summarized
as follows:

\begin{itemize}
	\item We propose ViTAE, a multimodal self-supervised framework that addresses the spatial and semantic discrepancies between vision and touch. We identify the ambiguity arising from the global-to-local nature of visual–tactile observations as a key challenge in cross-modal predictive learning and integrate pixel-level masked modeling with latent-space context prediction.

	\item We introduce Cross-Prompted Context Prediction, a self-supervised pretext task that conditions cross-modal prediction on partial observations of the target modality. It incorporates instance-specific contextual cues into the supervision of the source encoder without requiring explicit spatial correspondence annotations.

	\item ViTAE achieves strong performance across diverse downstream tasks. Further experiments demonstrate that learning with prompts improves downstream performance and strengthens spatial associations between vision and touch.
\end{itemize}

\section{Related Work}
\label{rela}

\subsection{Visual-Tactile Perception}
The synergy of vision and touch, inspired by their complementary functions in human perception, has emerged as a central research area in robotics and embodied artificial intelligence \cite{li2024vision, liu2025aligning}. Vision provides rich spatial and contextual information, whereas tactile sensing supplies local physical cues. Recently, vision-based tactile sensors have gained significant attention for their high spatial resolution \cite{yuan2017gelsight,donlon2018gelslim,lambeta2020digit, sun2025tactile}. The shift from 1D signals to 2D tactile imaging has significantly enhanced machines' ability to interpret touch \cite{yuan2017gelsight}. Tactile sensors capture fine-grained gel deformations to enable delicate robotic operations such as force estimation \cite{higuera2025sparsh}, precision grasping \cite{murooka2025tact}, and manipulation of transparent objects \cite{tong2025can}. T3 \cite{t3} and Sparsh \cite{higuera2025sparsh} introduce a family of general touch representations for various touch-centric tasks. Beyond tactile-only applications, such systems are increasingly integrated with other sensory modalities. \cite{feng2025play} dynamically fuses visual-tactile signals with visual and auditory data to accomplish complex tasks like liquid pouring and pin insertion. Visual-tactile sensing is also widely used in static scenarios, including material classification \cite{tag} and object shape reconstruction \cite{of2}. Recent research \cite{unitouch, anytouch, tvl, tvllink} explores how large language models can use visual--tactile data across tasks.

Although prior studies \cite{tag, mvitac, vitapes} have explored SSL for vision and touch, they primarily validate the feasibility of existing SSL paradigms \cite{moco, mae} that leave the intrinsic challenges of visual-tactile alignment under-explored. Instead, we design a pretraining strategy specifically for bridging the visual-tactile spatial and semantic gaps. Thus, we concentrate on the task of vision-tactile collaboration, rather than purely tactile tasks such as force estimation or slip detection \cite{t3, higuera2025sparsh}.

\subsection{Multimodal Self-Supervised Learning}

Existing multimodal SSL methods can be roughly divided into ID \cite{simclr, moco, byol} and MDM \cite{mae, baobeit, cae} approaches. ID treats each pair as a distinct instance, and the model is optimized to distinguish between different instances. In multimodal learning, samples from different modalities that belong to the same instance naturally form positive pairs. Contrastive learning uses these pairs to align representations in a shared embedding space for image--text~\cite{clip}, video--text~\cite{li2025vlrt}, and visual--tactile data~\cite{mvitac, tag}. Self-supervision can also exploit spatial or temporal dependencies within individual samples~\cite{mae, chen2024srsc}. Inspired by masked language modeling, MDM uses the spatial context provided by visible patches to reconstruct masked image patches~\cite{mae, baobeit}. MDM demonstrates superior scalability and decent structural awareness, yielding strong performance across dense prediction tasks \cite{mae, cae}. Building upon its success in unimodal learning, the MDM paradigm is increasingly adopted for multimodal learning \cite{crossmae, cavmae, georgescu2023audiovisual}. IDs focus on inter-instance global discriminability but lack spatial sensitivity, which requires modeling the local structure within each image. In contrast, MDMs learn intra-instance low-level representations without semantic alignment. To leverage their complementary strengths, recent methods \cite{crossmae, cavmae, li2025cross} combine the designs of IDs and MDMs.

Despite advances in multimodal SSL~\cite{zong2024self,gui2024survey}, relating a local tactile observation to the corresponding region of a visual scene remains challenging. Building on cross-modal reconstruction~\cite{crossmae,georgescu2023audiovisual}, ViTAE uses features from part of the current target observation to guide cross-modal prediction of the remaining patch embeddings.

\subsection{Learning with Prompts}
The core design of prompt learning involves feeding task-aware textual instructions as input to guide pretrained language models toward a deep understanding of the task. Prompts provide fixed templates or task-specific context, optimizing the input distribution to better align with the knowledge priors of pretrained models. Partially deterministic templates restrict the prediction space and direct the model's attention to task-relevant features, thereby facilitating efficient task adaptation and knowledge extraction. The concept of prompt learning is successfully extended to the multimodal domain \cite{zong2024self}. %
Learning with prompts has emerged as a foundational paradigm, demonstrating that task-aware knowledge can be elicited and adapted through optimized contextual representations. Different from CLIP-based methods \cite{clip, coop, li2026learnmat, khattak2023maple} that utilizes prompts for global representation alignment, we utilize prompts to deliver spatial and structural conditions for local latent reconstruction in the latent space.

\section{Method}
\label{method}
\begin{figure}[t]
	\begin{center}
		\includegraphics[width=0.9\linewidth]{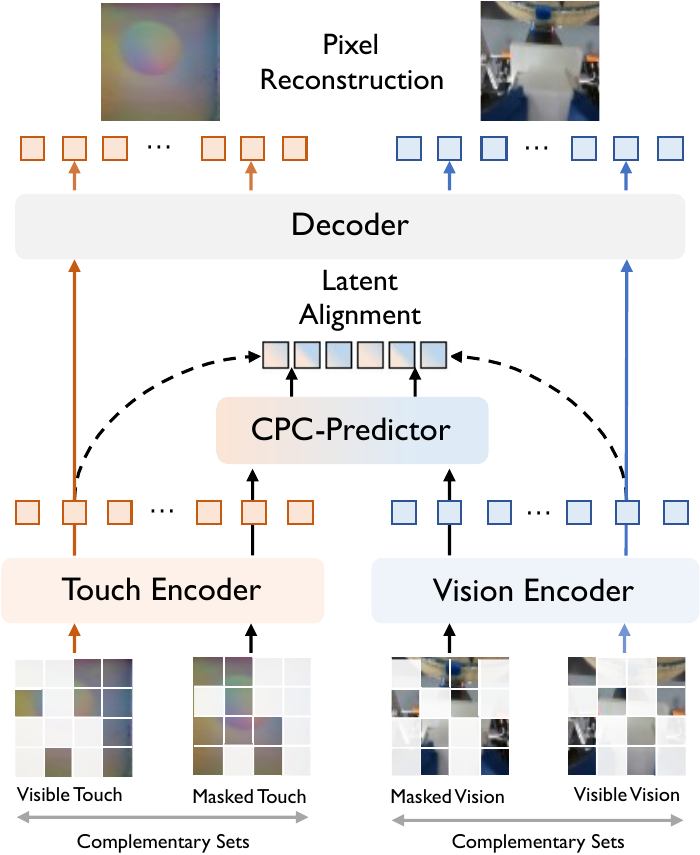}
	\end{center}
	\caption{The illustration of ViTAE. The architecture consists of two pipelines: (i) the encoder-decoder pipeline for masked data modeling in pixel space; (ii) the encoder-predictor pipeline for the cross-prompted context prediction task in latent space. The input images are partitioned into two complementary sets, defined as visible patches and masked patches. }
	\label{vitae}
\end{figure}

The proposed ViTAE aims to learn joint and coordinated visual-tactile representations to facilitate effective transfer to downstream vision-tactile tasks. The framework shown in Fig. \ref{vitae} is a multi-branch architecture that integrates both encoder-decoder and encoder-predictor pipelines: (i) Learning intra-modal representations in pixel space. ViTAE introduces multimodal masked data modeling for vision and touch, employing an encoder-decoder flow and a reconstruction loss. (ii) Learning inter-modal coordinated representations in latent space. ViTAE further introduces a cross-modal context prediction task, employing an encoder-predictor flow and an alignment loss. The following section elaborates on the network architecture and training objectives in detail.

\subsection{Architecture Design}

\textbf{Inputs.} ViT \cite{vit} takes uniformly divided image patches as input. Following MAE \cite{mae}, we adopt the random masking strategy to mask a random subset of patches, partitioning the image into two complementary subsets: visible patches and masked patches. For each modality, we encode the visible and masked patches separately using the same encoder. Self-attention operates only within each subset.

\textbf{Encoder.} We build two separate ViT encoders $\mathcal{F}^v$ and $\mathcal{F}^t$ for vision and touch, respectively. The encoders embed both visible patches and masked patches into patch embeddings $\mathbf{X_{vis}}$ and $\mathbf{X_{mask}}$ via linear projection, and then add positional embeddings $\mathbf{E^{pos}}$ to retain spatial information. These embeddings are then fed into a stack of transformer blocks that apply multi-head self-attention and feed-forward layers, producing the latent representation $\mathbf{Z}$:
\begin{equation}
	\begin{aligned}
	\mathbf{Z_{vis}} &= \mathcal{F}(\mathbf{X_{vis}} + \mathbf{E^{pos}_{vis}}), \\
	\mathbf{Z_{mask}} &= \mathcal{F}(\mathbf{X_{mask}} + \mathbf{E^{pos}_{mask}}).
	\end{aligned}
\end{equation}

\textbf{Decoder.} The decoder $\mathcal{G}$ has a similar structure to the encoder, but is shallower and shared between both modalities. The decoder reconstructs the masked patches $\mathbf{Y}$ from their corresponding visible latent representations $\mathbf{Z_{vis}}$ in the pixel space. It takes as input both $\mathbf{Z_{vis}}$ and a set of learnable mask tokens $\mathbf{q_m}$, which serve as queries corresponding to the masked patches, and finally predicts the pixel values for each masked patch:
\begin{equation}
	\label{eq2}
	\begin{aligned}
		\mathbf{\widehat{Y}} &= \mathcal{G}(\mathbf{Z_{vis}}, \mathbf{q_m}).
	\end{aligned}
\end{equation}

\begin{figure}[t]
	\begin{center}
		\includegraphics[width=0.9\linewidth]{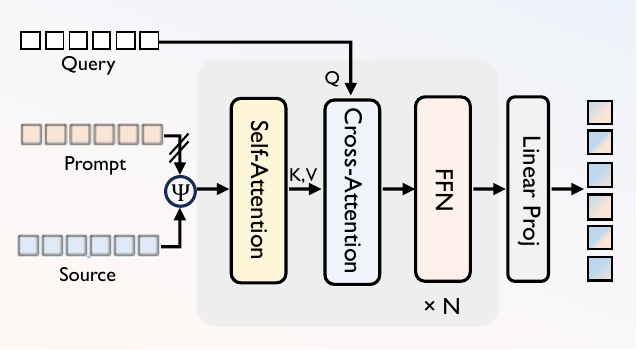}
	\end{center}
	\caption{Architecture of the cross-prompted context predictor. We apply stop-gradient to the contextual prompts.}
	\label{fig4}
\end{figure}

\textbf{Predictor.} The cross-modal context predictor $\mathcal{P}$ promotes structure-aware and region-aware interaction between two modalities in the latent space. We build the predictor by stacking a series of transformer blocks that are based on cross-attention, self-attention, and feed-forward net, as shown in Fig. \ref{fig4}. The shared predictor predicts the latent representations of visible patches in the target modality from the latent representations of masked patches in the source modality, conditioned on the masked patches of the target modality.

For vision-to-touch prediction, the masked visual features $\mathbf{Z}^v_{\mathbf{mask}}$ serve as the source. The tactile prompts $\mathbf{Z}^t_{\mathbf{mask}}$ and prediction targets $\mathbf{Z}^t_{\mathbf{vis}}$ represent the masked and visible patches of the same tactile image, respectively. These two patch sets are disjoint and together cover the entire tactile image. Each learnable query in $\mathbf{q}_{\mathbf{n}}$ corresponds to one visible tactile patch and attends to the source and prompt tokens through the stacked cross-attention layers of $\mathcal{P}$:
\begin{equation}
	\label{eq3}
	\begin{aligned}
		\mathbf{\widehat{Z}}^t &= \mathcal{P}(\mathbf{q}_\mathbf{n}, \Psi(\text{stopgrad}[\mathbf{Z}^t_{\mathbf{mask}}], \mathbf{Z}^v_{\mathbf{mask}})).
	\end{aligned}
\end{equation}
In Eq.~(\ref{eq3}), $\Psi(\cdot)$ concatenates the source and prompt tokens, and $\text{stopgrad}[\cdot]$ blocks gradients through the prompts. We initialize the learnable queries from a Gaussian distribution $\mathcal{N}(0, 0.02^2)$ and add to each query the fixed 2D sine--cosine positional embedding of its target patch. For touch-to-vision prediction, we exchange the roles of vision and touch and reuse the same predictor.

\subsection{Training Objective}
\textbf{Multimodal Masked Data Modeling.} MAE reconstructs the vanilla image patches in pixel space, enhancing intra-modal representation ability and structural awareness. Following Eq.~(\ref{eq2}), the shared decoder reconstructs the masked visual and tactile patches $\mathbf{\widehat{Y}}^v$ and $\mathbf{\widehat{Y}}^t$ from their respective visible latent representations $\mathbf{Z}^v_{\mathbf{vis}}$ and $\mathbf{Z}^t_{\mathbf{vis}}$. We compute the reconstruction loss only over the masked patches.
\begin{equation}
	\begin{aligned}
		\mathcal{L}_{\text{recon}} = \mathcal{D}_m(\mathbf{Y}^v, \mathbf{\widehat{Y}}^v) + \mathcal{D}_m(\mathbf{Y}^t, \mathbf{\widehat{Y}}^t).
	\end{aligned}
\end{equation}
Following the standard MAE design, $\mathcal{D}_m$ denotes the dense loss of Mean Squared Error.

\textbf{Cross-Prompted Context Prediction.} The predictor tries to infer unseen contexts from prior information, and aligns them in the embedding space. ViTAE employs a symmetric design in the predictor, enabling $\langle \text{vision}\mapsto \text{touch} \rangle$ and $\langle \text{touch}\mapsto \text{vision} \rangle$ bi-direction prediction. It computes the predicted latent $ \mathbf{\widehat{Z}}^v$ and $\mathbf{\widehat{Z}}^t$ for vision and touch by Eqn. (\ref{eq3}). The alignment loss is formulated as follows:
\begin{equation}
	\begin{aligned}
		\mathcal{L}_{\text{align}}\!=\!\mathcal{D}_n\!(\text{stopgrad}[\mathbf{Z}^v_{\mathbf{vis}}], \mathbf{\widehat{Z}}^v)\!+\!\mathcal{D}_n\!(\text{stopgrad}[\mathbf{Z}^t_{\mathbf{vis}}], \mathbf{\widehat{Z}}^t).
	\end{aligned}
\end{equation}
We use the Mean Squared Error loss for $\mathcal{D}_n(\cdot)$. We apply stop-gradient to both regression targets to help prevent representation collapse.

\textbf{Overall Objective.} The overall pretraining objective is formulated as the weighted sum of the above two losses with a coefficient $\lambda$:
\begin{equation}
	\label{eq6}
	\begin{aligned}
		\mathcal{L} = \mathcal{L}_{\text{recon}} + \lambda \cdot \mathcal{L}_{\text{align}}.
	\end{aligned}
\end{equation}
We retain only the encoders for downstream evaluation.

\subsection{Design Discussion}

\begin{figure}[!t]
    \centering
    \includegraphics[width=\linewidth]{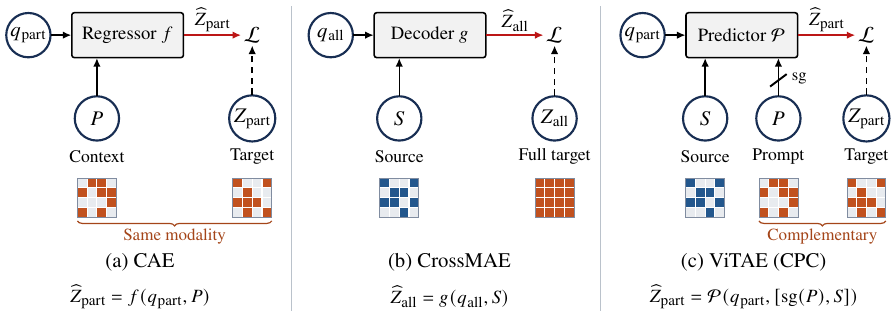}
    \caption{Latent prediction in (a) CAE~\cite{cae}, (b) CrossMAE~\cite{crossmae}, and (c) ViTAE. Blue and orange cells mark source and target patches, respectively. The subscripts $\mathrm{part}$ and $\mathrm{all}$ distinguish a subset of target positions from the full grid. Red arrows indicate predictions, dashed arrows indicate supervision, and $\operatorname{sg}$ denotes stop-gradient.}
    \label{fig:latent-prediction}
\end{figure}

\textbf{Target context and prediction ambiguity.}
Consider the pavement and grass in Fig.~\ref{fig:fig1a}. Let $S$ denote the visual features and $q$ a query at a fixed tactile position. If contacts with these two surfaces yield different targets $Y_1$ and $Y_2$ for the same $(S,q)$, a predictor $f(S,q)$ must give a single answer. For two equally likely contacts, the prediction minimizing the expected squared error is $(Y_1+Y_2)/2$. This ambiguity persists even with a more expressive predictor. Uncertainty about the contact can cause errors even with accurate visual features.

CPC conditions the prediction on a prompt $P$ from the current contact. For fixed encoders, let $X=(S,q)$ and denote the target embedding in Eq.~(5) by $Y\in\mathbb{R}^d$. For inputs $U$, the conditional mean $m(U)=\mathbb{E}[Y\mid U]$ achieves the minimum expected MSE $\mathcal{R}^*(U)=\mathbb{E}[\|Y-m(U)\|_2^2]/d$. The law of total variance gives
\begin{equation}
    \label{eq:prompt-risk}
    \mathcal{R}^*(X)-\mathcal{R}^*(X,P)
    =\frac{1}{d}\mathbb{E}\!\left[\|m(X,P)-m(X)\|_2^2\right]\geq 0.
\end{equation}
The prompt strictly reduces this minimum if it changes the conditional mean with positive probability, even when the target distribution has multiple modes.

We partition the tactile patches into complementary sets $T_p$ and $T_t$, with $T_p \cup T_t=T$ and $T_p \cap T_t=\emptyset$, and encode them separately. In Eq.~(\ref{eq3}), the predictor uses $S$ and the tactile prompt from $T_p$ to predict the embeddings of $T_t$. In the reverse direction, a visual prompt $V_p$ provides scene context for predicting the complementary visual patches $V_t$ from touch. Randomly sampled contextual prompts may contain redundant or irrelevant information. Each query can attend selectively to source and prompt tokens relevant to its target. We stop gradients through both the prompt and the regression target. Each directional loss in Eq.~(5) thus updates the shared predictor and the source encoder, allowing each encoder to learn from context supplied by the other modality.

\textbf{Relation to predictive pretraining.} Fig.~\ref{fig:latent-prediction} compares the inputs and targets of three latent prediction tasks. Let $S$ denote source features and $P$ the features of a subset of target patches. CAE~\cite{cae} predicts masked patch embeddings from $(P,q)$, where $P$ represents the visible patches of the same image. The positional query $q$ locates a masked patch on the same grid as the visible patches. CrossMAE~\cite{crossmae} predicts all target patch embeddings from $(S,q)$ alone. CPC uses $(S,P,q)$ to predict the embeddings of the complementary set of target patches.

In VL-JEPA~\cite{chen2025vl}, a textual query provides semantic context for predicting a text embedding from a visual input. In vision-to-touch prediction, $q$ specifies a position on the tactile grid but cannot identify which surface in the scene touched the sensor. In Fig.~\ref{fig:fig1a}, the tactile prompt $P$ can distinguish pavement from grass even when $S$ and $q$ are fixed, guiding the predictor toward the visual cues relevant to each contact. This conditioning is independent of the fusion strategy. We concatenate $S$ and $P$ so that each query can attend to both. Section~\ref{ablation} examines the effects of removing prompts (Table~\ref{prompt}), shuffling each input separately (Fig.~\ref{fig:shuffled-inputs}), and changing the fusion strategy (Table~\ref{prompt_strategy}).

\textbf{Reason for Making Prediction in the Embedding Space.} A single visual scene can correspond to different tactile observations~\cite{visgel}. Even for the same object, the tactile image can vary with contact location, applied force, and sensor characteristics. We use pixel reconstruction in Eq.~(4) and predict patch embeddings across modalities in Eq.~(5). This design allows the cross-modal predictor to focus on shared properties such as surface texture without having to reproduce sensor-specific pixel intensities.

\section{Experiments}
\label{exper}

\begin{table*}[t]
	\caption{The pretraining and evaluation hyperparameters. 'MC': Material Recognition; 'RC': Rough Recognition; 'CMR': Cross-Modal Retrieval; 'GP': Grasping Prediction.}
	\centering
	\renewcommand{\arraystretch}{1.1}
	\setlength{\tabcolsep}{3mm}{
		\begin{tabular}{l|cc|cccc}
			\cmidrule(l{0\tabcolsep} r{0\tabcolsep}){1-7}
			\multirow{2}{*}{Setting} & \multicolumn{2}{c|}{Pretraining} & \multicolumn{4}{c}{Evaluation}  \\
			\cmidrule(l{0\tabcolsep} r{0\tabcolsep}){2-7}
			& ID-based & MDM-based & MC & RC & CMR & GP\\
			\cmidrule(l{0\tabcolsep} r{0\tabcolsep}){1-7}
			Backbone & \multicolumn{2}{c|}{ViT-S/16, ViT-B/16} & \multicolumn{4}{c}{ViT-S/16, ViT-B/16}\\
			\cmidrule(l{0\tabcolsep} r{0\tabcolsep}){1-7}
			Optimizer & LARS & AdamW  & \multicolumn{4}{c}{SGD}\\
			Optimizer Momentum & 0.9 & $\beta_1=0.9$, $\beta_2=0.95$  & \multicolumn{4}{c}{0.9}\\
			Weight Decay & 1e-6 & 5e-2 & \multicolumn{4}{c}{0.}\\
			Base Learning Rate & 6e-1 & 1e-3 & 1e-4 & 1e-5 & 3e-3 & 1e-4 \\
			Loss Function & InfoNCE & MSE &	\multicolumn{4}{c}{CE}\\
			\cmidrule(l{0\tabcolsep} r{0\tabcolsep}){1-7}
			Warmup Epochs & 10 & 30 & \multicolumn{2}{c}{-} & 5 & -\\
			Epochs & 300 & 300 & 30 & 30 & 60 & 60 \\
			Batch Size & 512 & 256 & 128 & 128 & 128 & 128 \\
			\cmidrule(l{0\tabcolsep} r{0\tabcolsep}){1-7}

			Data Augmentations &

			\makecell{
				\text{ResizedCrop},
				\text{HorizontalFlip},\\
				\text{ColorJitter},
				\text{GaussianBlur}, \\
				\text{Grayscale},
				\text{Solarize} \\
			}
			&
			\makecell{
				\text{ResizedCrop},
				\text{HorizontalFlip}\\
			}
			&
			\multicolumn{4}{c}{
				\makecell{
					\text{ResizedCrop},
					\text{HorizontalFlip} \\
			}}
			\\

			\cmidrule(l{0\tabcolsep} r{0\tabcolsep}){1-7}
		\end{tabular}
	}
	\label{imple_details}
\end{table*}
\begin{table}[t]
	\caption{The statistics of dataset used in this work.}
	\centering
	\renewcommand{\arraystretch}{1.1}
	\setlength{\tabcolsep}{3mm}{
		\begin{tabular}{c|c|c|c}

			\cmidrule(l{0\tabcolsep} r{0\tabcolsep}){1-4}
			Dataset & Size  & Sensor & Task\\
			\cmidrule(l{0\tabcolsep} r{0\tabcolsep}){1-4}
			\multicolumn{4}{c}{\textit{\bfseries Pretraining}} \\
			\cmidrule(l{0\tabcolsep} r{0\tabcolsep}){1-4}
			VisGel \cite{visgel} & 598k & GelSight  &\multirow{4}{*}{\makecell{Visual-Tactile \\ Self-Supervised \\ Representation \\ Learning}}\\
			TAG \cite{tag}& 250k & GelSight \\
			OFR \cite{ofr}& 98k & GelSlim \\
			OF2 \cite{of2}& 100k & Taxim \\
			\cmidrule(l{0\tabcolsep} r{0\tabcolsep}){1-4}
			\multicolumn{4}{c}{\textit{\bfseries Evaluation}} \\
			\cmidrule(l{0\tabcolsep} r{0\tabcolsep}){1-4}
			TAG \cite{tag}& 121k & GelSight & \makecell{Material Classification, \\ Roughness Classification, \\ Cross-Modal Retrieval} \\
			\cmidrule(l{0\tabcolsep} r{0\tabcolsep}){1-4}
			OFR \cite{ofr}& 98k & GelSlim & Cross-Modal Retrieval\\
			\cmidrule(l{0\tabcolsep} r{0\tabcolsep}){1-4}
			Calandra \cite{calandra} & 18k & GelSight & Grasping Prediction \\
			\cmidrule(l{0\tabcolsep} r{0\tabcolsep}){1-4}
			TacQuad~\cite{anytouch} & 32k & \makecell{GelSight \\ DIGIT \\ DuraGel} & Cross-sensor Classification \\
			\cmidrule(l{0\tabcolsep} r{0\tabcolsep}){1-4}
		\end{tabular}
	}
	\label{dataset}
	\vspace{-10pt}
\end{table}

\subsection{Datasets and Implementation Details}
\textbf{Datasets.} We pretrain on over 1.04M visual--tactile pairs from egocentric recordings in TAG~\cite{tag}, workbench recordings in VisGel~\cite{visgel} and OFR~\cite{ofr}, and synthetic data in OF2~\cite{of2} (Table~\ref{dataset}). We evaluate material and roughness classification on TAG, cross-modal retrieval on TAG and OFR, robotic grasping prediction on Calandra~\cite{calandra}, and cross-sensor material classification on TacQuad~\cite{anytouch}. AnyTouch~\cite{anytouch} and AnyTouch~2~\cite{feng2026anytouch2} also use TAG for both pretraining and material classification.

\textbf{Data Splits.} All methods use the same downstream splits with disjoint training and test pairs. In each comparison, SSL methods share the pretraining data. Our full unlabeled corpus covers all TAG test recordings and all 100 OFR test objects. It includes all 29,879 TAG material test pairs, 7,335 of 8,085 TAG roughness test pairs, and all retrieval test pairs on TAG (4,000) and OFR (19,828). Evaluation on these pairs is transductive. We hold out Calandra and TacQuad from pretraining.

\textbf{Comparison Baselines.} We conduct comparisons across several SSL approaches, including ID-based methods, SimCLR \cite{simclr}, and MoCo v3 \cite{moco}, MDM-based MAE multimodal variants  \cite{georgescu2023audiovisual} like MidFusion-MAE (partially shared encoder, shared decoder), Separate-MAE (different encoder, shared decoder), and Share-MAE (shared encoder, shared decoder), as well as CAV-MAE \cite{cavmae}, a powerful hybrid baseline that incorporates multi-modal MAE with contrastive learning. Although CAV-MAE is originally designed for audio and video, it can be easily extended to other multimodal settings. We also reproduce four self-supervised methods for visual--tactile pretraining, namely VTCMC~\cite{tag}, MViTac~\cite{mvitac}, SARL~\cite{sarl}, and ViTaPEs~\cite{vitapes}. VTCMC employs a multiview contrastive learning framework, which learns tactile representations by explicitly correlating them with visual data in multimodal pairs. MViTac utilizes both intra-modal and inter-modal contrastive objectives to directly align visual and tactile images at the instance level. SARL extends BYOL with spatially-aware saliency alignment, tailored to the spatial reasoning demands of vision-touch understanding. ViTaPEs introduces a novel multi-scale positional encoding mechanism to integrate geometric cues from both modalities.

\textbf{Implementation Details.} For both the visual and tactile branches,
we follow the settings of MAE \cite{mae} that adopt the standard ViT \cite{vit} as the encoders and a shallow stack of transformer blocks as the decoder. For a fair comparison, the training pipeline for methods of the same type is consistent. More setting details are listed in Table \ref{imple_details} for clarity.

\subsection{Material Property Recognition}

\textbf{Evaluation Setup.} On TAG, we evaluate material classification and binary roughness classification using linear probing and fine-tuning. We report final-epoch accuracy for vision alone (V), touch alone (T), and both modalities (V-T).

\textbf{Results.} ViTAE achieves the highest joint accuracy on both tasks under both protocols (Table~\ref{mpc}). Fine-tuning raises vision-only material accuracy from 78.6\% to 82.4\%. For roughness, vision-only accuracy falls from 83.2\% to 82.5\% and joint accuracy from 90.0\% to 89.3\%, while touch-only accuracy rises from 88.4\% to 88.5\%. With fewer training pairs for roughness than for material classification (35,119 vs.\ 91,982), updating the full visual encoder may encourage overfitting to incidental appearance cues. Linear probing updates only the classifier.

\begin{table*}
	\caption{Comparisons with Accuracy (\%) of material property recognition on TAG dataset. 'V': 'vision-only'; 'T': 'touch-only'; 'V-T': joint vision and touch. %
	The best results are marked in \textbf{bold}, and the suboptimal results are marked with \underline{underline}.}
	\label{mpc}
	\renewcommand{\arraystretch}{1.2}
	\centering
	\setlength{\tabcolsep}{4mm}{
		\adjustbox{max width=\linewidth}{
		\begin{tabular}{l!{\thickvrule}ccc!{\thickvrule}ccc!{\thickvrule}ccc!{\thickvrule}ccc}
			\cmidrule(l{0\tabcolsep} r{0\tabcolsep}){1-13}
			\multirow{4}{*}{Method}
			& \multicolumn{6}{c|}{Material Classification} &  \multicolumn{6}{c}{Roughness Classification} \\
			\cmidrule(l{0\tabcolsep} r{0\tabcolsep}){2-13}
			& \multicolumn{3}{c|}{Linear Probing} & \multicolumn{3}{c|}{Fine-Tuning}
			&  \multicolumn{3}{c|}{Linear Probing} & \multicolumn{3}{c}{Fine-Tuning} \\
			\cmidrule(l{0\tabcolsep} r{0\tabcolsep}){2-13}
			& V & T & V-T & V & T & V-T &  V & T & V-T & V & T & V-T\\
			\cmidrule(l{0\tabcolsep} r{0\tabcolsep}){1-13}
			\multicolumn{12}{l}{\textit{\textbf{\textbf{Baselines Trained From Scratch}}}}\\
			ViT-S \cite{vit} & - & - & - & 65.0 & 57.2 & 73.2 & - & - & - & 73.1 & 56.1 & 80.8 \\
			ViT-B \cite{vit} & - & - & - & 67.0 & 60.2 & 75.7 & - & - & - & 75.5& 58.9& 81.1\\
			\cmidrule(l{0\tabcolsep} r{0\tabcolsep}){1-13}
			\multicolumn{12}{l}{\textit{\textbf{Instance Discrimination-Based Methods}}}\\
			SimCLR \cite{simclr}& 71.2& 62.5& 79.5 & 75.3& 67.0& 81.5 & 82.1& 83.8& 84.5 & 81.8& 83.5& 86.1\\
			MoCo v3 \cite{moco}& 74.2 & 66.1 & 83.2& 79.3& 69.8& 83.9 & 84.7& 86.3& 86.6 & 84.9& 86.8& 88.3 \\
			\cmidrule(l{0\tabcolsep} r{0\tabcolsep}){1-13}
			\multicolumn{12}{l}{\textit{\textbf{Masked Data Modeling-Based Methods}}}\\

			MidFusion-MAE \cite{georgescu2023audiovisual} & 62.9& 56.8& 75.3 & 70.5& 64.9& 80.8 & 80.5& 83.8& 84.8 & 82.1& 83.0& 85.1 \\

			Separate-MAE \cite{georgescu2023audiovisual} & 78.0 & 67.1& 83.5& \underline{81.7} & 72.3& 84.6 & 83.2& 87.4 &87.7 &84.9& 87.3& 87.7\\

			Share-MAE \cite{georgescu2023audiovisual} & 76.3& 64.7& 83.0 & 80.2& 70.8& 84.0 & 85.1& 87.3& 88.0 & \underline{86.7} & \underline{87.7}& 87.9 \\

			CAV-MAE \cite{cavmae}& \underline{80.1} & \underline{71.6} & \underline{83.6} & 80.6& \underline{72.9} & 84.7 & \textbf{86.0} & \underline{88.1} & \underline{89.3} & 85.8& \textbf{88.5} & \underline{88.6} \\
			\cmidrule(l{0\tabcolsep} r{0\tabcolsep}){1-13}
			\multicolumn{12}{l}{\textit{\textbf{Visual-Tactile Related Methods}}}\\

			VTCMC \cite{tag} & 69.2 & 58.7 & 77.6 & 73.3 & 66.1 & 80.8 & 79.9 & 80.3 & 81.2 & 81.2 & 82.9 & 85.5\\
			MViTac \cite{mvitac} & 74.8 & 67.8 & 83.3 & 79.9 & 71.3 & 84.4 & 85.3 & 86.6 & 87.0 & 85.1 & 87.2 & 88.3 \\
			ViTaPEs \cite{vitapes}& \textbf{80.3} & 70.7 & \underline{83.6} & 81.2 & 72.0 & \underline{84.8} & \underline{85.8} & 87.6 & 87.9 & \textbf{86.9} & 87.3 & 87.5 \\
			SARL \cite{sarl} & 75.9 & 68.2 & 83.4 & 79.7 & 72.0 & 84.6 & 85.0 & 87.0 & 87.3 & 85.5 & 87.6 & 88.5\\

			\cmidrule(l{0\tabcolsep} r{0\tabcolsep}){1-13}
			\rowcolor{mycolor!20}
			ViTAE (ours) & 78.6 & \textbf{74.8} & \textbf{84.0} & \textbf{82.4} & \textbf{77.0} & \textbf{85.5} & 83.2 & \textbf{88.4} & \textbf{90.0} & 82.5 & \textbf{88.5} & \textbf{89.3}\\
			\cmidrule(l{0\tabcolsep} r{0\tabcolsep}){1-13}

		\end{tabular}
	}}
\end{table*}

\begin{table}[t]
	\caption{Comparison of mAP (\%) for visual-tactile cross-modal retrieval. 'Avg.': Average. ViT-B is fully trained; the other methods update only the task head.}
	\label{cmr}
	\renewcommand{\arraystretch}{1.2}
	\centering
	\setlength{\tabcolsep}{2.3mm}{
		\adjustbox{max width=\linewidth}{
			\begin{tabular}{l|ccc|ccc}
				\cmidrule(l{0\tabcolsep} r{0\tabcolsep}){1-7}
				\multirow{2}{*}{Method} & \multicolumn{3}{c|}{TAG} & \multicolumn{3}{c}{OFR} \\
				\cmidrule(l{0\tabcolsep} r{0\tabcolsep}){2-7}

				& V$\rightarrow$T & T$\rightarrow$V & Avg. & V$\rightarrow$T & T$\rightarrow$V & Avg. \\
				\cmidrule(l{0\tabcolsep} r{0\tabcolsep}){1-7}
				ViT-B & 57.0 & 58.7 & 57.8 & 32.2 & 35.0 & 33.6 \\
				\cmidrule(l{0\tabcolsep} r{0\tabcolsep}){1-7}
				Separate-MAE  & 32.2 & 37.2 & 34.7 & 13.8& 16.8 & 15.3\\
				Share-MAE  & 49.9 & 51.3 & 50.6 & 23.1 & 25.4 & 24.3\\
				CAV-MAE & 42.2& 39.4& 40.8 & 17.0 & 20.2 & 18.6 \\
				\cmidrule(l{0\tabcolsep} r{0\tabcolsep}){1-7}
				VTCMC  & 53.0 & 55.6 & 54.3 & 31.3 & 30.7 & 31.0 \\
				ViTaPEs & 45.9 & 50.8 & 48.4 & 17.5 & 20.9 & 19.2 \\
				MViTac & \textbf{69.0} & \textbf{70.8} & \textbf{69.9} & \textbf{39.2} & \textbf{36.0} & \textbf{37.6} \\
				SARL & 65.1 & 66.7 & 65.9 & 34.1 & 33.4 & 33.7 \\
				\cmidrule(l{0\tabcolsep} r{0\tabcolsep}){1-7}
				\rowcolor{mycolor!20}
				ViTAE & \underline{65.9} & \underline{66.8} & \underline{66.4} & \underline{34.3} & \underline{35.2} & \underline{34.8}\\
				\cmidrule(l{0\tabcolsep} r{0\tabcolsep}){1-7}

			\end{tabular}
	}}

\end{table}

\begin{table}[t]
	\caption{Comparison of success rate (\%) for robot grasping prediction on Calandra dataset. }
	\label{grasping}
	\renewcommand{\arraystretch}{1.2}
	\centering
	\setlength{\tabcolsep}{4mm}{
		\adjustbox{max width=\linewidth}{
			\begin{tabular}{l!{\thickvrule}c!{\thickvrule}c}
				\cmidrule(l{0\tabcolsep} r{0\tabcolsep}){1-3}
				Method & Linear Probing  & Zero-Shot \\
				\cmidrule(l{0\tabcolsep} r{0\tabcolsep}){1-3}
				Chance  & - & 50.0 \\
				\cmidrule(l{0\tabcolsep} r{0\tabcolsep}){1-3}
				Separate-MAE & 73.2 & 53.0 \\
				Share-MAE & 67.6 & 43.6 \\
				CAV-MAE & \underline{75.1} & 59.7 \\
				\cmidrule(l{0\tabcolsep} r{0\tabcolsep}){1-3}
				VTCMC  & 58.6 & 50.9 \\
				MViTac  & 69.1 & 59.4 \\
				ViTaPEs   & 71.3 & \textbf{61.4} \\
				SARL & 68.5 & 56.4 \\
				\cmidrule(l{0\tabcolsep} r{0\tabcolsep}){1-3}
				\rowcolor{mycolor!20}
				ViTAE & \textbf{75.4} & \underline{60.1} \\
				\cmidrule(l{0\tabcolsep} r{0\tabcolsep}){1-3}

			\end{tabular}
	}}
\end{table}

\subsection{Visual-Tactile Cross-Modal Retrieval}

\textbf{Evaluation Setup.} Following~\cite{tag,ofr,unitouch}, we report mean average precision (mAP) for retrieval in both directions. A match requires the same material on TAG or the same object on OFR. We train linear projections on frozen features. The ViT-B/16 baseline uses supervised ImageNet-1K pretraining.

\textbf{Results.} ViTAE ranks second on both datasets (Table~\ref{cmr}). Its mAP is 66.4\% on TAG and 34.8\% on OFR, compared with 69.9\% and 37.6\% for MViTac, respectively. MViTac's contrastive loss~\cite{mvitac} encourages higher similarity for matched visual--tactile pairs than for mismatched pairs. This objective closely matches how retrieval candidates are ranked. ViTAE uses patch reconstruction and latent prediction without an explicit loss for ranking image pairs. This difference may explain the gap with frozen encoders.

\subsection{Robot Grasping Prediction}

\textbf{Evaluation Setup.} This task aims to predict whether a robotic gripper can successfully grasp and hold an object stably. Following prior work \cite{tag, mvitac}, we evaluate models through linear probing on the Calandra dataset, reporting results with success rate (\%). In Table~\ref{grasping}, \emph{Zero-Shot} refers to training-free nearest-prototype classification. We use labeled Calandra training examples to construct success and failure prototypes with frozen encoders. No model parameters are updated. For each grasp, we concatenate the $\ell_2$-normalized features of one visual image and two tactile images. We average the training vectors for each class and assign each test grasp to the prototype with higher cosine similarity. Notably, the pretraining data do not include the tactile style of the Calandra dataset.

\textbf{Results.} ViTAE achieves strong generalization in both linear probing and zero-shot settings, outperforming most compared approaches. Although it slightly trails ViTaPEs in the zero-shot setting, the results still validate its effectiveness in both supervised learning and out-of-domain generalization tasks.

\subsection{Cross-Sensor Material Classification}
\label{sec:tacquad}

\textbf{Evaluation Setup.} We evaluate on TacQuad~\cite{anytouch}, which we hold out from pretraining. The evaluation covers 14 material categories, with 23,189 training pairs and 8,421 test pairs. For each sensor, we train a linear classifier on concatenated features from the frozen visual and tactile encoders. GelSight is a sensor type seen during pretraining. DIGIT and DuraGel are unseen sensor types.

\textbf{Results.} ViTAE achieves the highest accuracy on seen GelSight and unseen DuraGel sensors. On the unseen DIGIT sensor, ViTAE reaches 75.7\%, close to the best result (Table~\ref{tab:tacquad}). The results show that ViTAE can learn features that transfer across tactile sensor types.

\begin{table}[t]
    \caption{Joint visual--tactile material classification accuracy (\%) on TacQuad with linear probing.}
    \label{tab:tacquad}
    \centering
    \renewcommand{\arraystretch}{1.1}
    \begin{tabularx}{\linewidth}{l!{\thickvrule}>{\centering\arraybackslash}X!{\thickvrule}*{2}{>{\centering\arraybackslash}X}}
        \cmidrule(l{0\tabcolsep} r{0\tabcolsep}){1-4}
        \multirow{2}{*}{Method} & Seen sensor & \multicolumn{2}{c}{Unseen sensors} \\
        \cmidrule(l{0\tabcolsep} r{0\tabcolsep}){2-4}
         & GelSight & DIGIT & DuraGel \\
        \cmidrule(l{0\tabcolsep} r{0\tabcolsep}){1-4}
        Share-MAE   & 77.1 & 75.5 & 78.8 \\
        Separate-MAE & 78.5 & \textbf{76.9} & \underline{83.5} \\
        CAV-MAE      & 72.7 & 73.0 & 78.2 \\
        MViTac       & 70.0 & 70.5 & 73.4 \\
        ViTaPEs      & \underline{78.9} & \underline{76.1} & 82.6 \\
        \cmidrule(l{0\tabcolsep} r{0\tabcolsep}){1-4}
        \rowcolor{mycolor!20}
        ViTAE        & \textbf{82.8} & 75.7 & \textbf{84.8} \\
        \cmidrule(l{0\tabcolsep} r{0\tabcolsep}){1-4}
    \end{tabularx}
\end{table}

\subsection{Ablation Study}
\label{ablation}
\textbf{Evaluation Setup.} Unless otherwise specified, all ablations use ViT-S/16 and the same 20\% pretraining subset.

\begin{table}[t]
	\caption{Performance comparison on TAG benchmark of material recognition with linear probing and visual-tactile cross-modal retrieval under different $\lambda$ values.}
	\label{lambda}
	\renewcommand{\arraystretch}{1.2}
	\centering
	\setlength{\tabcolsep}{3.7mm}{
		\adjustbox{max width=\linewidth}{
		\begin{tabular}{c!{\thickvrule}ccc!{\thickvrule}ccc}
			\cmidrule(l{0\tabcolsep} r{0\tabcolsep}){1-7}
			\multirow{2}{*}{$\lambda$}
			& \multicolumn{3}{c|}{Material Classification} & \multicolumn{3}{c}{Cross-Modal Retrieval}\\
			\cmidrule(l{0\tabcolsep} r{0\tabcolsep}){2-7}
			& V & T & V-T & V$\rightarrow$T & T$\rightarrow$V & Avg. \\
			\cmidrule(l{0\tabcolsep} r{0\tabcolsep}){1-7}
			0 & 69.8 & 57.5 & 78.0 & 31.5 & 33.7 & 32.6 \\
			0.5 & 72.2 & 63.2 & 80.1 & 48.8 & 48.2 & 48.5\\
			\rowcolor{mycolor!20}
			1.0  & 75.5 & 74.0 & 81.6 & 62.1 & 63.2 & 62.6 \\
			2.0  & 75.7 & 78.0 & 81.5 & 66.0 & 65.6 & 65.8\\
			\cmidrule(l{0\tabcolsep} r{0\tabcolsep}){1-7}

		\end{tabular}
	}}
\end{table}
\begin{table}[t]
	\caption{Analysis on the design of cross-modal context prediction task on TAG dataset.}
	\label{pred_design}
	\renewcommand{\arraystretch}{1.2}
	\centering
	\setlength{\tabcolsep}{3.0mm}{
		\adjustbox{max width=\linewidth}{
		\begin{tabular}{c!{\thickvrule}ccc!{\thickvrule}ccc}
			\cmidrule(l{0\tabcolsep} r{0\tabcolsep}){1-7}
			\multirow{2}{*}{Setting}
			& \multicolumn{3}{c|}{Material Classification} & \multicolumn{3}{c}{Cross-Modal Retrieval}\\
			\cmidrule(l{0\tabcolsep} r{0\tabcolsep}){2-7}
			& V & T & V-T & V$\rightarrow$T & T$\rightarrow$V & Avg. \\
			\cmidrule(l{0\tabcolsep} r{0\tabcolsep}){1-7}
			Separate-MAE & 69.8 & 57.5 & 78.0 & 31.5 & 33.7 & 32.6 \\
			\cmidrule(l{0\tabcolsep} r{0\tabcolsep}){1-7}
			w/ Only V $\mapsto$ T & 72.1 & 59.4 & 79.6 & 35.3 & 33.4 & 34.3\\
			w/ Only T $\mapsto$ V & 70.5 & 71.6 & 81.1 & 39.1 & 39.7 & 39.4\\
			\rowcolor{mycolor!20}
			w/ All  & 75.5 & 74.0 & 81.6 & 62.1 & 63.2 & 62.6 \\
			\cmidrule(l{0\tabcolsep} r{0\tabcolsep}){1-7}

		\end{tabular}
	}}
\end{table}

\textbf{Contributions of the Cross-Modal Context Prediction.} ViTAE consists of two pretext tasks: masked data modeling and cross-modal context prediction. The former serves as the base pretraining strategy for intra-modal representation learning. Therefore, we analyze the impact of the proposed cross-modal context prediction by controlling the coefficient $\lambda$ in the objective function (see Eqn. (\ref{eq6})). Table \ref{lambda} shows the quantitative results for different lambda. When $\lambda = 0$, the model degenerates into a MDM baseline model similar to Separate-MAE. The results show a substantial improvement over the baseline at a moderate value of $\lambda=0.5$ across both downstream tasks, indicating the effectiveness of the introduced cross-modal context prediction. As $\lambda$ increases to 1.0 and 2.0, material recognition accuracy tends to saturate, whereas cross-modal retrieval performance continues to exhibit marginal yet consistent gains. For simplicity, we set $\lambda=1.0$ as the default value in the following experiments.

\textbf{Designs of the Cross-Modal Context Prediction.} Table \ref{pred_design} reports the comparative results in the predictive flow direction. The unidirectional prediction consistently outperforms MAE, and bidirectional prediction further yields a clear performance gain, indicating a progressive benefit from stronger cross-modal prediction. Notably, predicting vision from touch (T$\mapsto$V) is more effective than predicting touch from vision (V$\mapsto$T) on both recognition and cross-modal retrieval. We conjecture that tactile observations provide localized but highly discriminative physical cues, which help reduce the ambiguity of visual representations, while the reverse direction remains more ambiguous due to multiple possible contact points in a visual scene. Moreover, bidirectional prediction (All) leads to a substantial improvement in cross-modal retrieval, suggesting that reciprocal predictive constraints encourage a shared embedding space that better supports cross-modal alignment.

\begin{table}[t]
	\caption{Performance comparison of models with and without conditional prompts for contextual prediction. 'Lin.': 'Linear probing'; 'FT': 'Fine-tuning'. }
	\label{prompt}
	\renewcommand{\arraystretch}{1.2}
	\centering
	\setlength{\tabcolsep}{2.4mm}{
		\adjustbox{max width=\linewidth}{
		\begin{tabular}{c!{\thickvrule}cc!{\thickvrule}cc!{\thickvrule}c}
			\cmidrule(l{0\tabcolsep} r{0\tabcolsep}){1-6}
			\multirow{2}{*}{Setting}
			& \multicolumn{2}{c|}{Material Cls.} &  \multicolumn{2}{c|}{Roughness Cls.} &  \multicolumn{1}{c}{CMR}\\
			\cmidrule(l{0\tabcolsep} r{0\tabcolsep}){2-6}
			& \multicolumn{1}{c}{Lin.} & \multicolumn{1}{c|}{FT.}
			&  \multicolumn{1}{c}{Lin.} & \multicolumn{1}{c|}{FT.}
			& Avg. \\
			\cmidrule(l{0\tabcolsep} r{0\tabcolsep}){1-6}
			ViT-S & - & 73.2 & - & 80.8 & 38.3\\
			CAV-MAE & 81.1 & 84.3 & 89.4 & 89.1 & 43.6\\
			\cmidrule(l{0\tabcolsep} r{0\tabcolsep}){1-6}
			Prompt-only w/ Grad & 71.2 & 75.7 & 87.7 & 88.3 & 27.6 \\
			ViTAE w/o prompt & 80.6 & 84.1 & 88.5 & 88.8 & 60.1 \\
			\rowcolor{mycolor!20}
			w/ Prompt  & 81.6 & 85.0 & 89.6 & 89.6 & 62.6 \\
			\cmidrule(l{0\tabcolsep} r{0\tabcolsep}){1-6}

		\end{tabular}
	}}
\end{table}

\begin{figure}[!t]
    \centering
    \includegraphics[width=\linewidth]{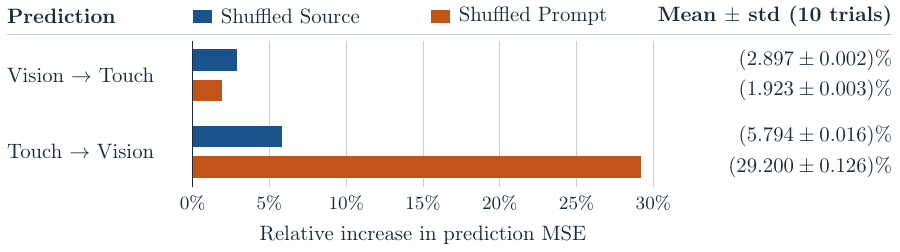}
    \caption{Relative increase in latent prediction MSE over matched pairs after shuffling source features or prompts separately (mean $\pm$ std over 10 trials).}
    \label{fig:shuffled-inputs}
\end{figure}

\begin{table}[t]
	\caption{Fusion of source features and prompts for roughness classification on TAG and cross-modal retrieval on OFR.}
	\label{prompt_strategy}
	\renewcommand{\arraystretch}{1.2}
	\centering
	\setlength{\tabcolsep}{3.7mm}{
		\adjustbox{max width=\linewidth}{
			\begin{tabular}{c!{\thickvrule}ccc!{\thickvrule}ccc}
				\cmidrule(l{0\tabcolsep} r{0\tabcolsep}){1-7}
				\multirow{2}{*}{Strategy}
				& \multicolumn{3}{c|}{Rough Classification} & \multicolumn{3}{c}{Cross-Modal Retrieval}\\
				\cmidrule(l{0\tabcolsep} r{0\tabcolsep}){2-7}
				& V & T & V-T & V$\rightarrow$T & T$\rightarrow$V & Avg. \\
				\cmidrule(l{0\tabcolsep} r{0\tabcolsep}){1-7}
				Cross-Attn & 81.0 & 86.5 & 88.3 & 27.2 & 33.3 & 30.3\\
				\rowcolor{mycolor!20}
				Concat  & 82.9 & 87.4 & 89.6 & 30.5 & 37.0 & 33.7\\
				\cmidrule(l{0\tabcolsep} r{0\tabcolsep}){1-7}

			\end{tabular}
	}}
\end{table}

\begin{table}[t]
	\caption{The effect of mask ratios. We evaluate material recognition on TAG and cross-modal retrieval on OFR.}
	\label{mask_ratio}
	\renewcommand{\arraystretch}{1.2}
	\centering
	\setlength{\tabcolsep}{3.7mm}{
		\adjustbox{max width=\linewidth}{
			\begin{tabular}{c!{\thickvrule}ccc!{\thickvrule}ccc}
				\cmidrule(l{0\tabcolsep} r{0\tabcolsep}){1-7}
				\multirow{2}{*}{Ratio}
				& \multicolumn{3}{c|}{Material Classification} & \multicolumn{3}{c}{Cross-Modal Retrieval}\\
				\cmidrule(l{0\tabcolsep} r{0\tabcolsep}){2-7}
				& V & T & V-T & V$\rightarrow$T & T$\rightarrow$V & Avg. \\
				\cmidrule(l{0\tabcolsep} r{0\tabcolsep}){1-7}
				25\% & 68.5 & 54.0 & 75.6 & 28.2 & 36.5 & 32.3\\
				\rowcolor{mycolor!20}
				50\%  & 75.5 & 74.0 & 81.6 & 30.5 & 37.0 & 33.7\\
				75\% & 73.3 & 74.5 & 81.3 & 30.1 & 34.1 & 32.1 \\
				\cmidrule(l{0\tabcolsep} r{0\tabcolsep}){1-7}

			\end{tabular}
	}}
\end{table}
\begin{figure*}[!t]
	\begin{center}

		\begin{minipage}{0.27\linewidth}
			\centering
			\includegraphics[width=\linewidth]{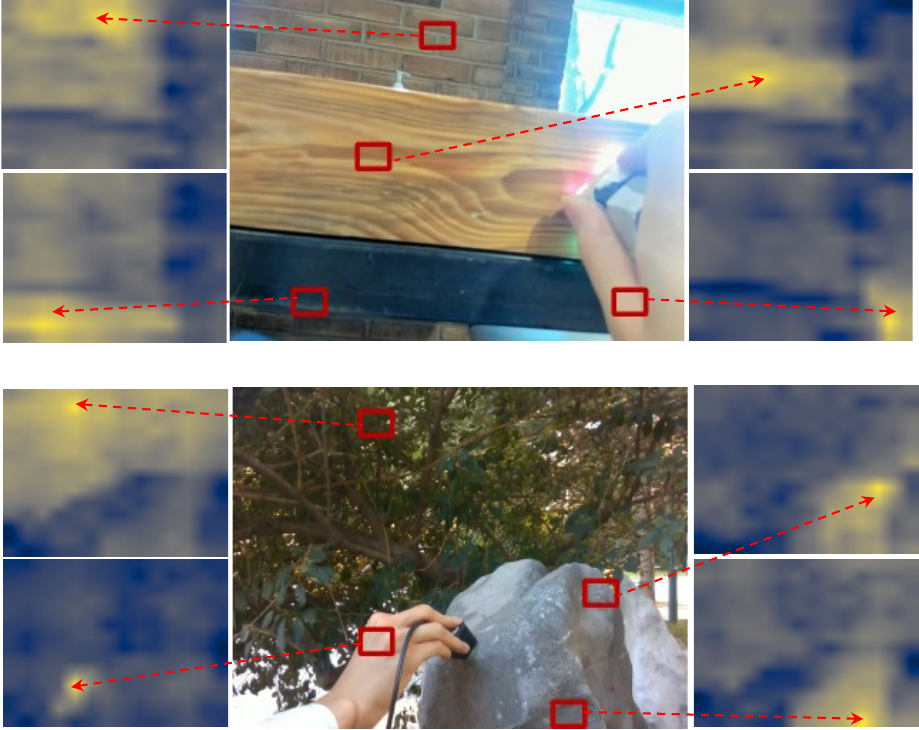}
			\vspace{5pt}
		\end{minipage}
		\begin{minipage}{0.27\linewidth}
			\centering
			\includegraphics[width=\linewidth]{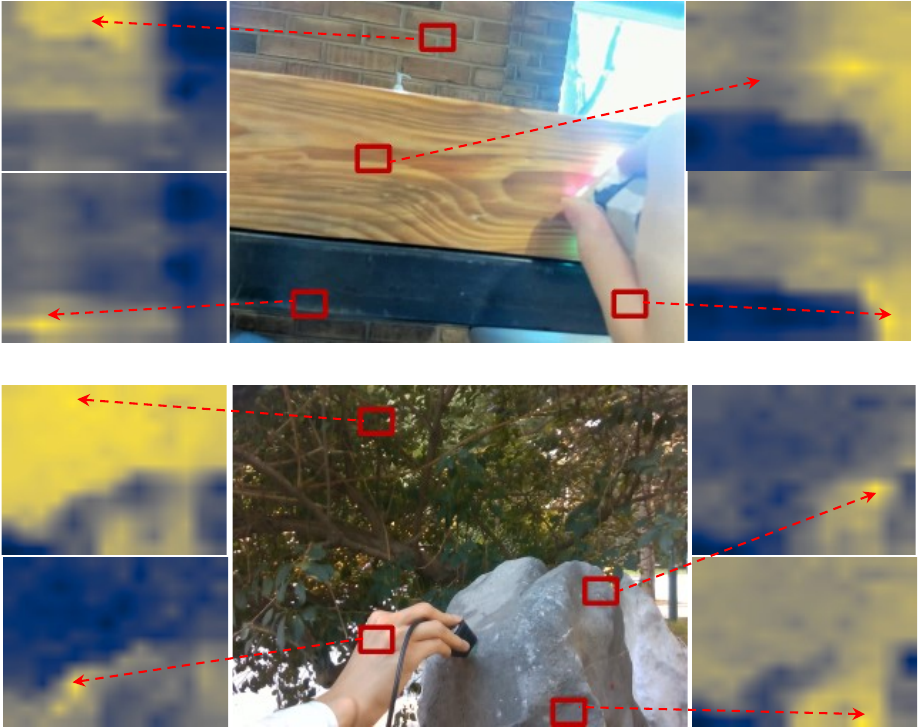}
			\vspace{5pt}
		\end{minipage}
		\begin{minipage}{0.27\linewidth}
			\centering
			\includegraphics[width=\linewidth]{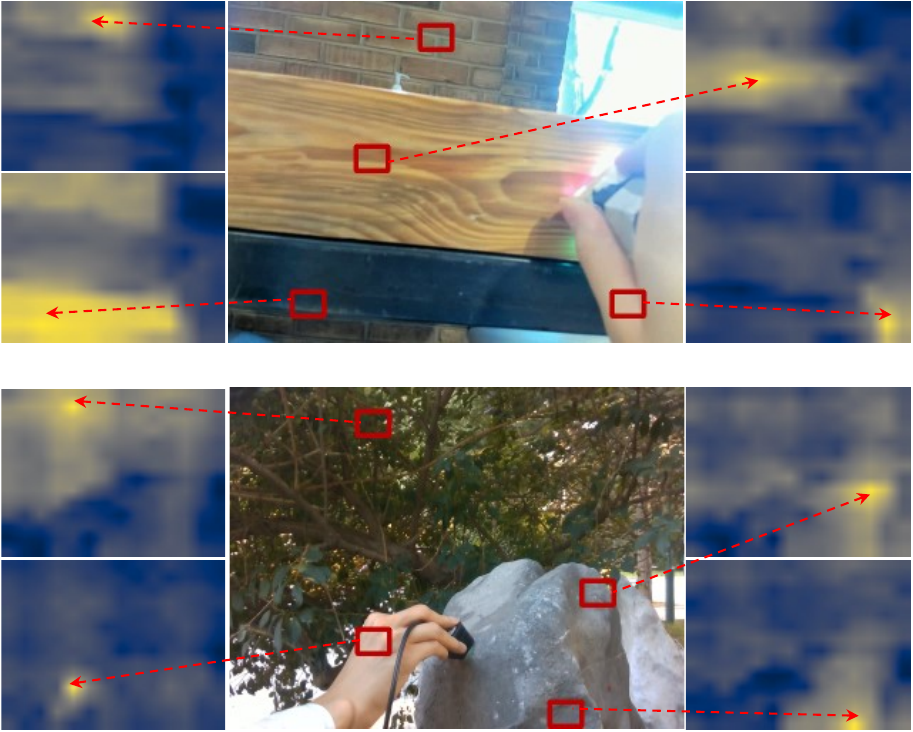}
			\vspace{5pt}
		\end{minipage}
		\begin{minipage}{0.27\linewidth}
			\centering
			\includegraphics[width=\linewidth]{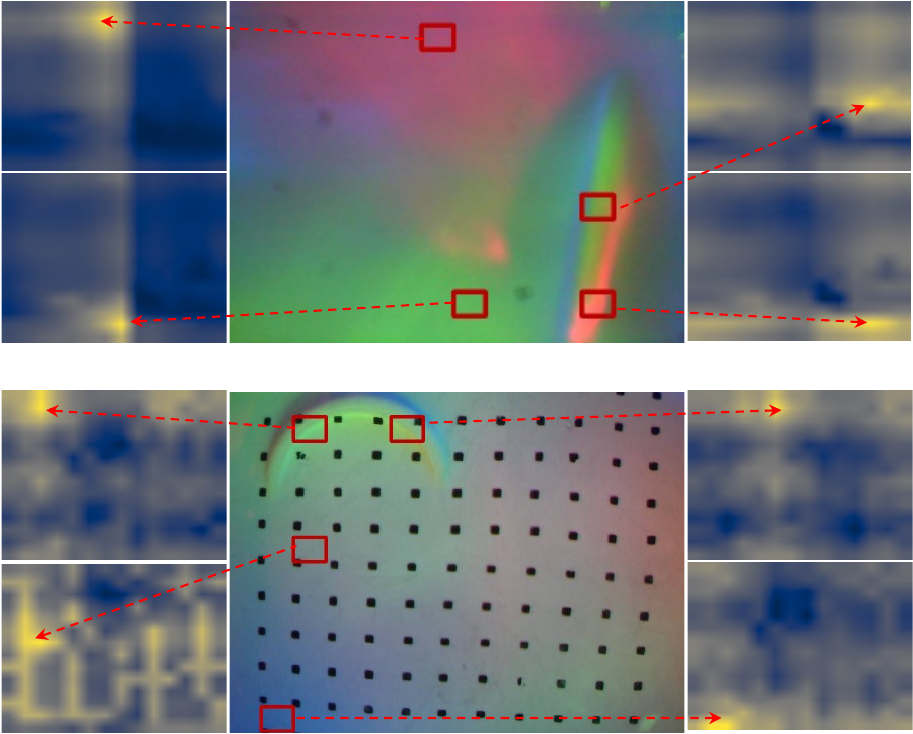}
			\subcaption{Separate-MAE}
		\end{minipage}
		\begin{minipage}{0.27\linewidth}
			\centering
			\includegraphics[width=\linewidth]{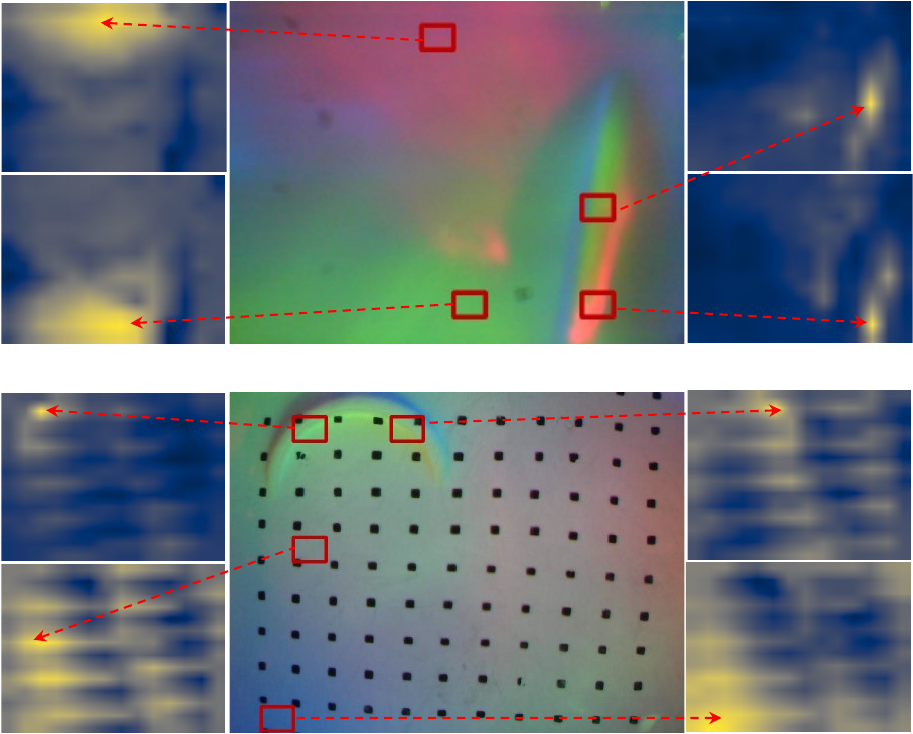}
			\subcaption{ViTaPEs}
		\end{minipage}
		\begin{minipage}{0.27\linewidth}
			\centering
			\includegraphics[width=\linewidth]{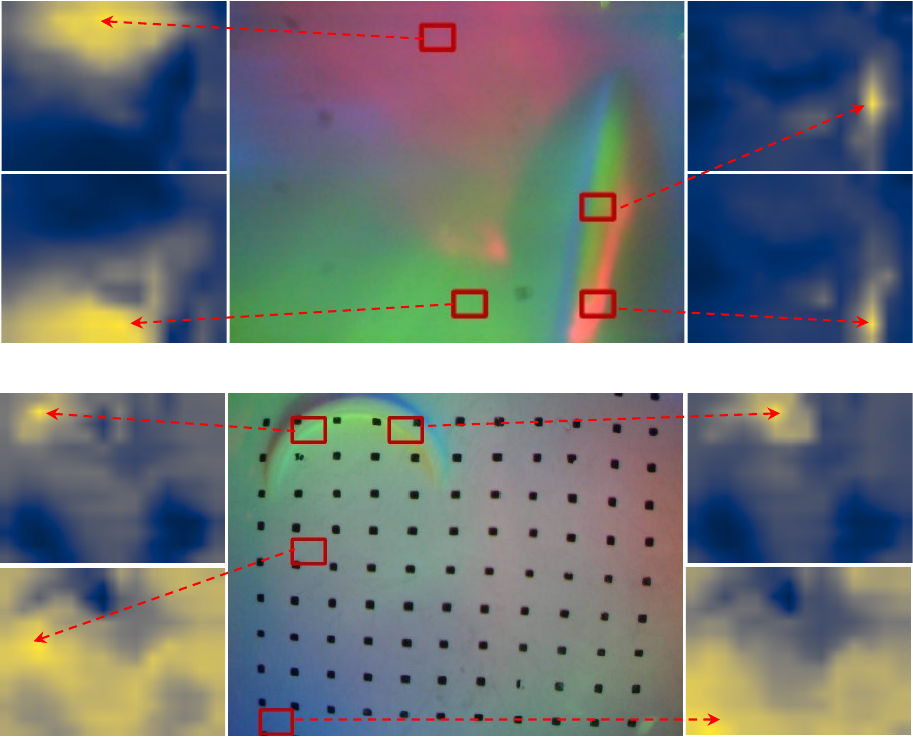}
			\subcaption{ViTAE}
		\end{minipage}
	\end{center}
	\caption{Attention maps generated from different query patches on visual/tactile images. For each query (marked with a red box), we show its corresponding attention map, and we report four queries for each sample. }
	\label{intra_modal_visualize}

\end{figure*}
\begin{table}[t]
	\caption{Comparison on the parameters and FLOPs.}
	\label{param}
	\renewcommand{\arraystretch}{1.2}
	\centering
	\setlength{\tabcolsep}{3.7mm}{
		\adjustbox{max width=\linewidth}{
			\begin{tabular}{c|c|c}
				\cmidrule(l{0\tabcolsep} r{0\tabcolsep}){1-3}
				Methods & Param (M) & FLOPs (G)\\
				\cmidrule(l{0\tabcolsep} r{0\tabcolsep}){1-3}
				Separate-MAE & 50.48 & 8.50 \\
				CAV-MAE & 46.53 & 8.45 \\
				MViTac & 86.22 & 17.08 \\
				\cmidrule(l{0\tabcolsep} r{0\tabcolsep}){1-3}
				ViTAE & 58.75 & 12.55 \\
				\cmidrule(l{0\tabcolsep} r{0\tabcolsep}){1-3}
			\end{tabular}
	}}
\vspace{-10pt}
\end{table}
\textbf{Contributions of the Prompts.} In the \emph{Prompt-only w/ Grad} variant (Table~\ref{prompt}), we remove the cross-modal source tokens from both branches. Each branch predicts visible patch features using only prompts from the same modality and learnable queries. Gradients flow through the prompts to the encoder, while the regression targets remain detached. Retrieval mAP is 27.6\% with prompts alone, 60.1\% with the cross-modal source alone, and 62.6\% with both. Adding prompts to the cross-modal source improves all five metrics, with the largest gain in retrieval. %

\textbf{Influences of Prompts.} To test whether the predictor uses both inputs, we froze ViTAE and evaluated 29,879 TAG material test pairs. We shuffled either source features or prompts within each batch so that every sample received the selected input from a different pair. We kept the other input, masks, queries, and targets fixed. As shown in Fig.~\ref{fig:shuffled-inputs}, shuffling either input increased prediction MSE in both directions. Even with 50\% of the target patches available as prompts, the predictor relied on the paired cross-modal source. Shuffling prompts affected touch-to-vision prediction most, consistent with the ambiguity of inferring a global scene from a local touch.

\textbf{Fusion Strategies for CPC.} To investigate the influence of the fusion strategy, we keep the prediction task fixed and compare two implementations of $\Psi(\cdot)$ in Eq.~(\ref{eq3}). With sequential cross-attention (Cross-Attn), the queries first attend to the contextual prompts and subsequently to the source features, formulated as $\mathrm{CA}(\mathrm{CA}(\mathbf{q},\mathbf{p},\mathbf{p}),\mathbf{Z},\mathbf{Z})$. With concatenation (Concat), the queries jointly attend to the source and prompt tokens. As shown in Table~\ref{prompt_strategy}, concatenation consistently outperforms sequential cross-attention across all evaluated settings, improving joint roughness classification accuracy from 88.3\% to 89.6\% and average retrieval mAP from 30.3\% to 33.7\%. These results support our choice of simple concatenation for implementing CPC.

\textbf{Influence of Masking Ratio.} We conducted experiments with different masking ratios, including 25\%, 50\%, and 75\%, and the results are shown in Table \ref{mask_ratio}. We observe that a mask ratio of 25\% leads to significantly worse performance on the recognition task. This is consistent with the previous claim that MDM is designed to learn intra-modal representations, and an excessively low mask ratio may harm its representational capacity \cite{mae}. The most balanced performance is achieved with a mask ratio of 50\%, and higher ratios do not yield further gains. Thus, we adopt a mask ratio of 50\% by default unless otherwise specified.

\begin{figure*}[!t]
	\begin{center}
	\includegraphics[width=0.8\linewidth]{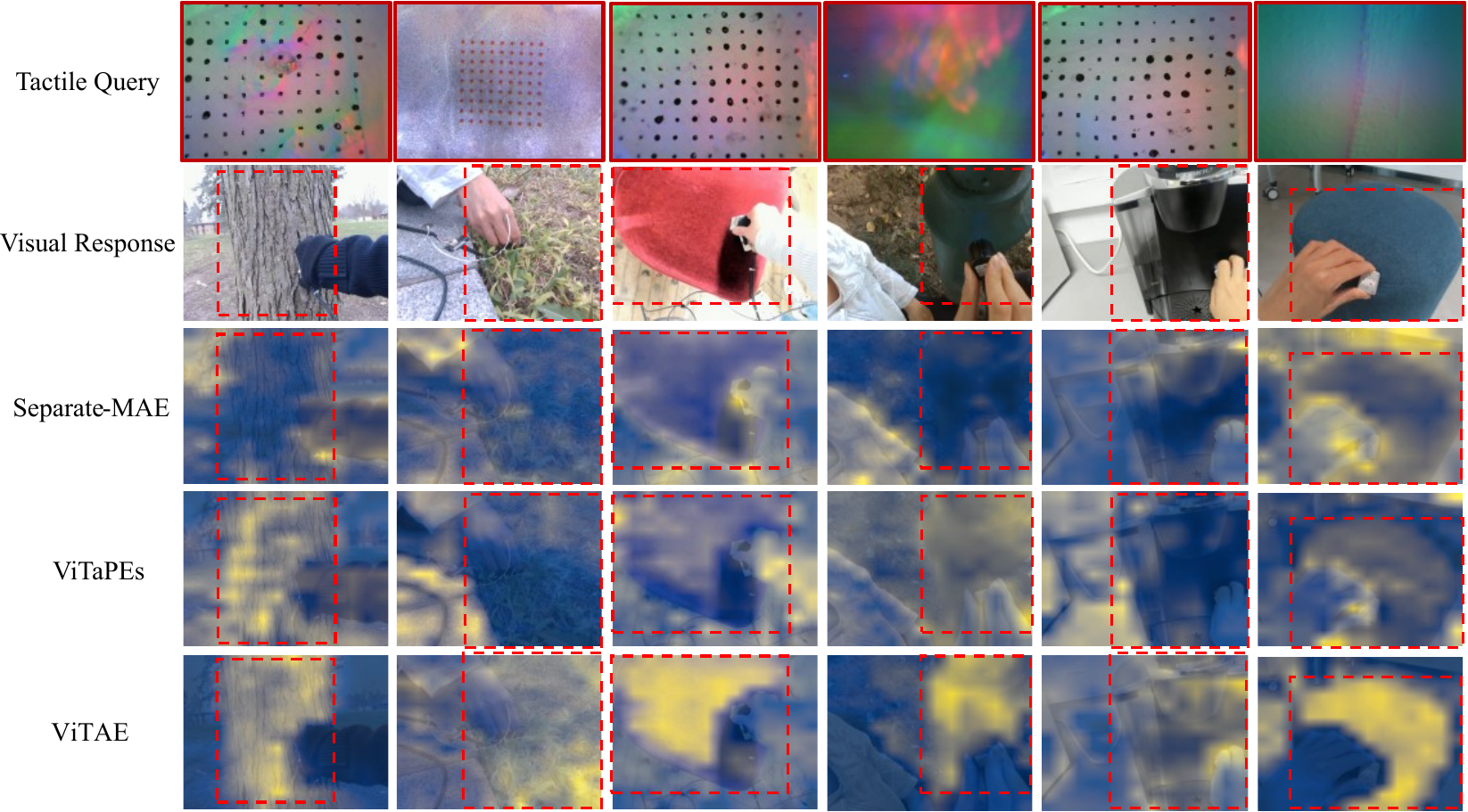}
	\end{center}
	\caption{Attention visualization on the visual images (the 2nd row), queried by the corresponding full tactile images (the 1st row). We present the results of Separate-MAE (the 3rd row), ViTaPEs (the 4th row), and ViTAE (the 5th row) on diverse tactile sensors. The red dotted box represents the correct response target. Brighter regions indicate a stronger response of the visual modality to the tactile signals. Compared to other methods, ViTAE more accurately captures the correspondence between tactile sensations and the correct contacted objects.}
\label{t2v_visualize}
\end{figure*}

\textbf{Computation Efficiency.}
Table \ref{param} compares model parameters and computational FLOPs.
Compared to other MDM-based methods, ViTAE introduces a modest increase in parameters, primarily due to the context predictor, along with an increase in FLOPs from prompt embedding encoding. Discarded after pretraining, they add no inference cost.

\textbf{Scalability of ViTAE.} Table \ref{scale} shows that ViTAE consistently improves with larger backbones and longer training across all downstream tasks.   Since ViTAE is built on masked data modeling, it does not depend on batch size for contrasting between instances, so we keep the batch size fixed.
\begin{table*}[!t]
	\caption{Scaling experiments with different backbones and training epochs on TAG dataset.}
	\label{scale}
	\renewcommand{\arraystretch}{1.2}
	\centering
	\setlength{\tabcolsep}{3.7mm}{
		\adjustbox{max width=\linewidth}{
			\begin{tabular}{cc|ccc|ccc|ccc}
				\cmidrule(l{0\tabcolsep} r{0\tabcolsep}){1-11}
				\multirow{2}{*}{Backbones} & \multirow{2}{*}{Epoch}
				& \multicolumn{3}{c|}{Material Classification} &
				\multicolumn{3}{c|}{Roughness Classification} & \multicolumn{3}{c}{Cross-Modal Retrieval}\\
				\cmidrule(l{0\tabcolsep} r{0\tabcolsep}){3-11}
				& & V & T & V-T & V & T & V-T & V$\rightarrow$T & T$\rightarrow$V & Avg.\\
				\cmidrule(l{0\tabcolsep} r{0\tabcolsep}){1-11}
				ViT-S/16 & 200 & 74.0 & 74.1 & 81.3 & 82.5 & 87.2 & 89.2 & 55.7 & 58.4 & 57.1 \\
				ViT-S/16 & 300 & 75.5 & 74.0 & 81.6 & 82.9 & 87.4 & 89.6 & 62.1 & 63.2 & 62.6 \\
				ViT-B/16 & 200  & 77.9 & 74.1 & 83.9 & 82.5 & 88.3 & 89.8 & 64.5 & 61.7 & 63.1\\
				ViT-B/16 & 300 & 78.6 & 74.8 & 84.0 & 83.2 & 88.4 & 90.0 & 65.9 & 66.8 & 66.4 \\
				\cmidrule(l{0\tabcolsep} r{0\tabcolsep}){1-11}

			\end{tabular}

	}}
\end{table*}

\textbf{Attention Visualization.} We visualize the attention maps corresponding to different patches for visual and tactile modality in Fig. \ref{intra_modal_visualize} to facilitate a better understanding of the intra-modal representations learned by ViTAE. Following the standard ViT practices, we treat a selected patch as the query and compute its attention weights over all patches within the same image. This reveals whether the model can distinguish between distinct objects within an image by attending to semantically related regions. It shows that ViTAE can more accurately distinguish the target object from irrelevant regions across different patches, whereas the attention maps of the baseline are more diffuse and prone to background interference.

We further visualize the visual-tactile correspondence across diverse tactile sensors in Fig. \ref{t2v_visualize}. The visualization reflects the correspondence of the tactile signal to the object in the visual image, which means the touched object should exhibit a strong response to its corresponding tactile signal. This process is somewhat similar to the audio-visual source localization task. Fig. \ref{t2v_visualize} presents the results of Separate-MAE, ViTaPEs, and ViTAE on diverse tactile sensors, including out-of-distribution tactile data styles (the 2nd, 4th, and 6th columns) not seen in the pretraining data. ViTAE generally localizes the correct object in the visual modality in response to tactile queries, particularly in scenes with simple backgrounds. However, under complex background conditions, the attention response can occasionally exhibit ambiguous activations.

\begin{table}[t]
    \caption{Quantitation of touch-guided visual localization.}
    \label{tab:amr}
    \centering
    \footnotesize
    \renewcommand{\arraystretch}{1.15}
    \setlength{\tabcolsep}{2.5pt}
    \begin{tabularx}{\linewidth}{X!{\thickvrule}c!{\thickvrule}c!{\thickvrule}c}
        \cmidrule(l{0\tabcolsep} r{0\tabcolsep}){1-4}
        Method & Paired AMR (\%) & Shuffled AMR (\%) & $\Delta$AMR (\%) \\
        \cmidrule(l{0\tabcolsep} r{0\tabcolsep}){1-4}
        Separate-MAE & 35.31 & 35.24 & $+0.07$ \\
        CAV-MAE & 31.50 & 29.75 & $+1.75$ \\
        ViTaPEs & \underline{36.61} & 34.52 & $\underline{+2.09}$ \\
        \cmidrule(l{0\tabcolsep} r{0\tabcolsep}){1-4}
        ViTAE w/o prompt & 36.60 & 36.41 & $+0.19$ \\
        \rowcolor{mycolor!20}
        ViTAE & \textbf{37.45} & 34.17 & $\mathbf{+3.28}$ \\
        \cmidrule(l{0\tabcolsep} r{0\tabcolsep}){1-4}
    \end{tabularx}
    \vspace{-10pt}
\end{table}

To quantify the object-level correspondence in Fig.~\ref{t2v_visualize}, we evaluate 200 visual--tactile pairs from TAG, OFR, and TacQuad with frozen encoders. We score each visual patch by its maximum cosine similarity to the tactile patches, apply a spatial softmax, and bilinearly upsample the resulting map. The attention mass ratio (AMR) is the fraction of the visual response inside the touched object's bounding box. For each image and box, we average shuffled AMR over five touches from other objects in the same dataset and sensor group. Table~\ref{tab:amr} shows that ViTAE achieves the highest paired AMR (37.45\%) and the largest drop after shuffling ($\Delta$AMR, paired minus shuffled). This gap increases from 0.19\% without prompts to 3.28\% with prompts, indicating that the visual response becomes more selective for the paired touch.

\section{Conclusion}
\label{conclusion}

We presented ViTAE, a multimodal self-supervised framework for learning visual–tactile representations under partial spatial correspondence. Motivated by the ambiguity of predicting local tactile observations from global visual scenes, we introduced cross-prompted context prediction, which conditions cross-modal latent prediction on complementary target observations. Combined with masked data modeling, this formulation enables bidirectional representation learning without explicit contact-location annotations. Experiments demonstrate competitive performance across visual–tactile classification, retrieval, robotic grasping, and cross-sensor transfer. Further controlled experiments show that the predictor utilizes both source and target context, and that learning with prompts improves touch-dependent visual responses.

\textbf{Limitations.} Many visual--tactile datasets lack precise contact annotations in the camera view. Our localization evaluation measures correspondence at the object level and cannot distinguish contact sites within the same object. Identifying the exact contact site remains challenging when several regions have similar surface textures. Spatially calibrated data would enable contact-level evaluation.


\end{document}